\documentclass[10pt,twocolumn,letterpaper]{article}

\usepackage{cvpr}            % camera-ready

\usepackage{cuted}
\usepackage{amsmath,amssymb}
\usepackage{booktabs}
\usepackage{multirow}
\usepackage{adjustbox}
\usepackage[table]{xcolor}
\usepackage{graphicx}
\usepackage{placeins}

\definecolor{cvprblue}{rgb}{0.21,0.49,0.74}
\usepackage[pagebackref,breaklinks,colorlinks,allcolors=cvprblue]{hyperref}

\def\confName{CVPR}
\def\confYear{2027}

\title{ORDO: Order-Constrained Reference Memories\\for Label-Free Surgical Phase Recognition}

\author{Mohammad Almansoori and Ivo Gollini Navarrete\\
Mohamed bin Zayed University of Artificial Intelligence, Abu Dhabi, UAE\\
{\tt\small \{mohammad.almansoori, ivo.navarrete\}@mbzuai.ac.ae}\\[-0.8cm]
}

\begin{document}
\maketitle
\begin{strip}
\centering
\includegraphics[width=\textwidth]{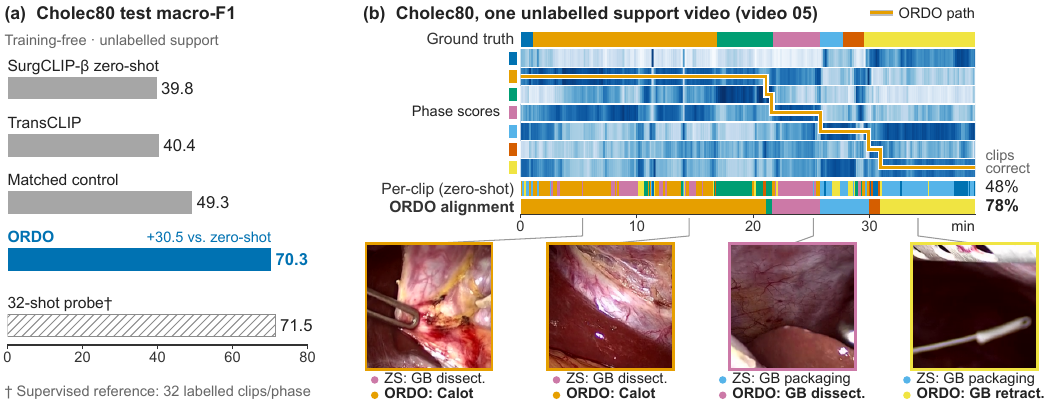}
\captionsetup{hypcap=false}
\captionof{figure}{\textbf{Reading a video as a whole operation turns a frozen model's noisy scores into reliable labels.} \textbf{(a)} Without annotation, training or test-time adaptation, ORDO, in blue, lifts its frozen base model from 39.8 to 70.3 macro-F1, above TransCLIP and a per-clip matched control, in grey, and within 1.2 F1 of the hatched bar, a supervised 32-shot linear probe. \textbf{(b)} Top: on an unlabelled support video, the blue heatmap shows the base model's score for each phase, darker being higher. Picking the top-scoring phase clip by clip gives the fragmented per-clip track (ZS), 48\% correct; aligning the whole video to the documented phase order follows the orange path through the same scores and gives the ORDO alignment track, 78\% correct. Bottom: frames labelled correctly by ORDO vs.\ mislabelled by ZS.}
\label{fig:teaser}
\end{strip}
\begin{abstract}
Surgical phase recognition depends on dense annotation. Surgical vision--language models recognise phases zero-shot, but their per-clip predictions are noisy: SurgCLIP-$\beta$, the strongest public surgical model, reaches only 39.8 macro-F1 on Cholec80. We show that these noisy scores become reliable labels once each video is aligned as a whole to the documented order of the procedure. We build on this observation to propose ORDO, which turns unlabelled recordings of past operations into an order-constrained reference memory. ORDO aligns each recording to the phase order by dynamic programming, refines the labels against the visual prototypes they define, and records the phase durations they imply; new videos are scored against the prototypes and segmented by an explicit-duration decoder, with no annotation, no training and no adaptation to the evaluated videos. ORDO sets a new state of the art for label-free phase recognition on Cholec80 and AutoLaparo, 70.3 and 67.6 macro-F1, 12.0 and 6.6 F1 above the previous state of the art; it outperforms training-free CLIP adaptation methods by 6 to 30 F1 on four test sets, improves SurgCLIP-$\beta$ on every test video and on Cholec80 exceeds a 16-shot linear probe. Controlled experiments trace the gain to labelling the support videos in order: ORDO beats per-clip labelling of the same scores in all 80 random support sets on Cholec80 and Strasbourg, order-free labellings that guarantee phase coverage recover none of it, and a wrong order collapses the method while deviations in the recordings do not. The two resources ORDO needs, unlabelled recordings and a documented sequence of steps, exist for any standardised procedure.
\end{abstract}
\section{Introduction}
\label{sec:intro}

Modern vision--language models (VLMs) exhibit outstanding zero-shot recognition, identifying visual categories from text alone~\cite{radford2021clip,zhai2023siglip}. Nevertheless, their predictions on untrimmed video are noisy, which limits their direct use for domain-specific tasks such as surgical phase recognition~\cite{perez2025surglavi}. Scoring a video clip by clip fragments long activities into short runs, favours visually dominant categories and confuses categories that look alike. Yet many activities are not arbitrary sequences of clips: a standardised procedure follows a sequence of steps, each occupying a long contiguous interval, and that order is written down~\cite{strasberg1995analysis,lalys2014spm}. In this work, we show that the documented order is enough to turn a frozen model’s noisy scores on \emph{unlabelled} recordings into reliable reference labels (\cref{fig:teaser}), and that a memory built from those labels recognises the steps of new recordings with no annotation, training or test-time adaptation.

Specifically, we develop this idea on surgical phase recognition, the assignment of every moment of an operative video to a phase of the procedure~\cite{maierhein2017sds,garrow2021phase}. Supervised models are accurate on public benchmarks~\cite{twinanda2017endonet,czempiel2020tecno,gao2021transsvnet}, but they are costly to train and to transfer: labelling one operation takes a trained annotator hours, phase definitions differ between institutions, and models trained at one hospital degrade at another~\cite{meireles2021sages,ward2021annotation,bar2020generalization}. Surgical VLMs~\cite{yuan2025surgvlp,yuan2024hecvl,yuan2024peskavlp,perez2025surglavi} recognise phases zero-shot from text, but their accuracy remains low: on Cholec80~\cite{twinanda2017endonet}, SurgCLIP-$\beta$ reaches 39.8 macro-F1. Recent methods close part of this gap by adapting on the videos being evaluated~\cite{zhang2026last,mohamed2026tasot} or by returning to labelled examples~\cite{yuan2025spa}. Yet none of them uses the documented phase order, which every surgical benchmark provides at no annotation cost, to label unlabelled recordings.

We introduce \textbf{ORDO} (Latin for \emph{order}), a method that builds an \emph{order-constrained reference memory} from these two resources, unlabelled recordings of past operations and their documented phase order, both of which exist wherever a standardised procedure is recorded. ORDO is strictly label-free: it uses no annotated support or test video, updates no network weights and does not adapt to the videos it is evaluated on, with a single set of hyper-parameters shared across all datasets. It labels each unlabelled \emph{support} video as a whole, by the segmentation into ordered phases that agrees best with the frozen model's scores, found exactly by dynamic programming; on Cholec80 this alone raises the accuracy of the support-clip labels from 58\% to 77\%. The labelled support videos then supply a compact memory: one visual prototype per phase, refined by re-aligning the labels against it, and the duration of each phase, which sets the time scale of an explicit-duration semi-Markov decoder. The memory is built in seconds, and at test time the video encoder is the only neural model needed.

We evaluate ORDO on four public test sets covering three procedures: Cholec80 (cholecystectomy), AutoLaparo~\cite{wang2022autolaparo} (hysterectomy) and the Bern and Strasbourg centres of MultiBypass140~\cite{lavanchy2024multibypass} (gastric bypass). ORDO sets a new state of the art for label-free surgical phase recognition and outperforms every label-free method under one protocol. On Cholec80, the most strictly ordered procedure we study, it raises SurgCLIP-$\beta$ from 39.8 to 70.3 macro-F1 and from 57.9\% to 78.9\% accuracy, exceeds a linear probe trained on 16 annotated clips per phase and comes within 2 F1 of the same pipeline built from ground-truth labels; on the other three sets annotated probes stay ahead.

Aligning videos to an ordered transcript and training on the result is the basis of weakly supervised action segmentation~\cite{kuehne2017transcripts,richard2018nnviterbi}. ORDO brings this idea to a new setting with three changes: a frozen VLM is the only evidence, so nothing is trained; one shared transcript with omissions replaces per-video transcripts; and a prototype memory replaces the trained network. Our contributions are:
\begin{itemize}
    \item We propose \textbf{ORDO}, to the best of our knowledge the first label-free surgical phase recogniser that neither adapts on the videos under evaluation nor uses annotated examples: its reference memory is built from unlabelled recordings of other operations and the documented phase order alone.
    \item ORDO sets \textbf{a new state of the art for label-free phase recognition}, 70.3 and 67.6 macro-F1 on Cholec80 and AutoLaparo, 12.0 and 6.6 F1 above the previous best. Under one protocol it outperforms training-free CLIP adaptation methods~\cite{zanella2024transclip,karmanov2024tda,stojnic2024zlap} by 6 to 30 F1 on every test set and improves its base model on every one of 87 test videos.
    \item \textbf{Controlled analysis} traces the gain to labelling the support videos in order: ORDO beats per-clip labelling of the same scores by up to 21 F1 and in all 80 random support sets, order-free labellings that guarantee phase coverage recover none of the gain, and a wrong order collapses the method while deviations from it in the recordings cost little. The gain holds for a second base model and grows with more unlabelled video.
\end{itemize}
\section{Related Work}
\label{sec:related}

\noindent\textbf{Surgical phase recognition.}
Early systems aligned instrument-usage signals to a canonical workflow with HMMs and dynamic time warping~\cite{padoy2012statistical,forestier2012dtw,blum2010modeling}. Deep supervised models~\cite{twinanda2017endonet,jin2018svrcnet,czempiel2020tecno,gao2021transsvnet,liu2023lovit} remain the state of the art when dense annotations are available, but lose accuracy at other centres and on in-house recordings~\cite{bar2020generalization,kirtac2022realworld}. Label-efficient training reduces the annotation need without removing it~\cite{yu2019teacher,shi2021semisupervised,ramesh2023dissecting}.

\noindent\textbf{Surgical vision--language models.}
Pretraining on narrated lectures~\cite{yuan2025surgvlp,yuan2024hecvl,yuan2024peskavlp} or on a large clip--caption corpus~\cite{perez2025surglavi} yields models that recognise phases zero-shot from text. SPA~\cite{yuan2025spa} closes part of the gap to supervision with a few labelled shots per phase and a task-graph prior, TASOT~\cite{mohamed2026tasot} by segmenting each test video with multimodal optimal transport, LaST~\cite{zhang2026last} by training a temporal network on the unlabelled test videos from the model's own predictions. All three use labels or adapt on the videos being evaluated. ORDO does neither, building its memory once from unlabelled recordings of \emph{other} operations.

\noindent\textbf{Training-free and transductive adaptation of VLMs.}
CLIP-style models~\cite{radford2021clip} can be adapted without gradient updates by caching features of labelled examples~\cite{zhang2022tipadapter}, of examples retrieved by class name~\cite{udandarao2023susx} or of pseudo-labelled test samples~\cite{karmanov2024tda,zhang2024dmn}, and by transductive inference over a test batch~\cite{stojnic2024zlap,martin2024transductive,zanella2024transclip,zhu2024frolic}, which is sensitive to the batch's composition~\cite{zanella2025realistic}. LaFTer~\cite{mirza2023lafter} instead fine-tunes the encoder on pseudo-labels of an unlabelled image collection, obtained from a classifier trained on language-generated class descriptions. MARC~\cite{tamim2026marc} separates the labelling model from the retrieval representation, as ORDO does. In all of these, structure comes from the statistics of the data being classified, and self-labelling inherits its own errors~\cite{lee2013pseudo,arazo2020confirmation}. ORDO's structure comes from the documented order, and its memory is built once from other operations (\cref{sec:results}).

\noindent\textbf{Ordered-step alignment in video.}
Weakly supervised action segmentation aligns training videos to their ordered transcripts by dynamic programming, trains on the aligned labels, and applies the model to new videos~\cite{kuehne2017transcripts,richard2018nnviterbi}. Unsupervised segmentation imposes one fixed activity order with Viterbi decoding~\cite{kukleva2019cte} or temporal consistency without an order~\cite{xu2024asot}. Step localisation in instructional video aligns the steps of a known procedure to the video being evaluated~\cite{chang2019d3tw,dvornik2021dropdtw,dvornik2023stepformer,dvornik2022graph2vid,ashutosh2023videomined,mavroudi2023vina}. The same tools~\cite{sakoe1978dtw,rabiner1989hmm,yu2010hsmm} modelled surgical workflow before deep learning~\cite{blum2010modeling,dergachyova2016automatic}. ORDO follows the transcript-alignment paradigm of~\cite{kuehne2017transcripts,richard2018nnviterbi} with the three changes listed in \cref{sec:intro}, and adds a segment-mean objective whose omission penalty is calibrated to chance. We compare against DTW, Drop-DTW, HMM, HSMM, and order-free alignments of the same scores (\cref{sec:analysis}).

\section{Method}
\label{sec:method}

\begin{figure*}[t]
    \centering
    \includegraphics[width=\textwidth]{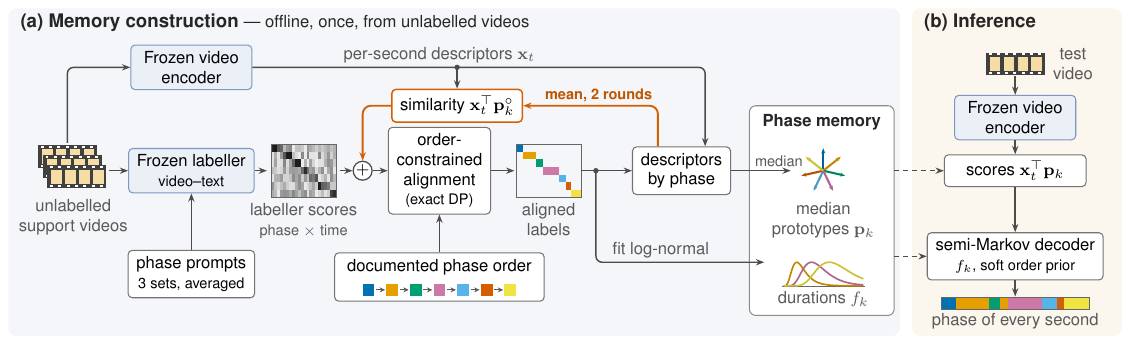}
    \caption{\textbf{ORDO.} \textbf{(a)} Memory construction, offline and without annotation: the frozen labeller scores every second of each unlabelled support video, each video is aligned to the documented order by an exact dynamic program, prototypes of the aligned descriptors feed two re-alignment rounds, and the final labels give one median prototype $\mathbf{p}_k$ and one log-normal duration $f_k$ per phase. \textbf{(b)} Inference: each test second is scored against the prototypes and a semi-Markov decoder assigns the phases with $f_k$ and a soft order prior.}
    \label{fig:overview}
\end{figure*}

\noindent\textbf{Problem setting and overview.}
A procedure has $K$ phases with textual names and a documented order $1,\dots,K$. We are given unlabelled \emph{support} videos of the procedure from operations other than those to be evaluated, and two frozen models: a \emph{labeller}, which scores video against textual phase descriptions, and a video \emph{encoder}, which embeds a short clip. The goal is to predict the phase $\hat{y}_t$ of every second $t$ of a test video; second $t$ is represented by 16 frames sampled at 1\,fps from $t-8$ to $t+7$. In our main configuration SurgCLIP-$\beta$~\cite{perez2025surglavi} plays both roles. ORDO builds a phase memory from the support videos once, offline, and applies it to test videos in the following order (\cref{fig:overview}): (1) The labeller scores every second of every support video against the phase descriptions (\cref{sec:scores}). (2) Each video is labelled as a whole by aligning these scores to the documented order with an exact dynamic program (\cref{sec:alignment}). (3) The labelled clips define one prototype per phase, the alignment is repeated with the prototypes as a second source of evidence, and the segment durations are recorded (\cref{sec:memory}). (4) At test time, the prototypes score each second and an explicit-duration semi-Markov decoder produces the phase sequence (\cref{sec:decoding}). The memory is $K$ prototypes and $K$ duration distributions.

\subsection{Per-Second Phase Scores}
\label{sec:scores}

Consider the second $t$ of a support video. Let $\mathbf{v}_t$ be the unit-norm contextual embedding of the centre frame of its window and $\mathbf{e}^{X}_k$ the text embedding of phase $k$ under prompt set $X$; the labeller score is the cosine similarity $s^{X}_{t,k}=\mathbf{v}_t^{\top}\mathbf{e}^{X}_k$. Because zero-shot scores depend strongly on wording~\cite{zhou2022coop,pratt2023cupl}, we ensemble three prompt sets~\cite{radford2021clip}: the descriptions released with the model ($R$), the official phase names ($N$) and one short paraphrase per phase naming its typical instruments and actions ($P$). With $z(\cdot)$ standardising a vector over phases,
\begin{equation}
\begin{gathered}
    z(\mathbf{a})_k = \frac{a_k-\mu(\mathbf{a})}{\sigma(\mathbf{a})+\epsilon},\qquad
    \bar{\mathbf{s}}_t = z\Big(\frac{1}{3}\sum_{X\in\{R,N,P\}} z\big(\mathbf{s}^{X}_t\big)\Big),\\
    \ell_{t,k} = \bar{s}_{t,k} - \log\sum_{j=1}^{K}\exp \bar{s}_{t,j}.
\end{gathered}
\label{eq:scores}
\end{equation}
Standardisation removes the offset and scale of cosine similarities, which vary with image content independently of the phase; $\ell_{t,k}$ is the log-probability of phase $k$ at second $t$. Labelling each second by $\arg\max_k \ell_{t,k}$~\cite{lee2013pseudo} gives support-clip labels that are only 58\% correct on Cholec80, and the errors propagate~\cite{arazo2020confirmation}. The next step removes nearly half of them without annotation, and re-alignment (\cref{sec:memory}) raises the accuracy to 81\%.

\subsection{Order-Constrained Support Labelling}
\label{sec:alignment}

Standard procedures are performed as ordered sequences of steps~\cite{strasberg1995analysis,reich1989hysterectomy,wittgrove2000bypass,lalys2014spm}, and every benchmark documents the phase order of its procedure. ORDO therefore labels each support video as a whole, choosing the segmentation into ordered phases that agrees best with the labeller.

\noindent\textbf{Objective.}
Let a support video have $T$ seconds. An \emph{order-consistent labelling} assigns each phase $k$ either no segment or a contiguous interval $I_k$ of at least $L_{\min}$ seconds, such that the intervals partition the video and appear in increasing order of $k$. With $\mathcal{A}$ the set of phases that receive a segment, ORDO maximises
\begin{equation}
    J = \sum_{k\in\mathcal{A}} \frac{1}{|I_k|}\sum_{t\in I_k}\ell_{t,k} \;-\; \lambda\,\big(K-|\mathcal{A}|\big),
    \label{eq:objective}
\end{equation}
the sum over segments of the \emph{mean} log-probability of each segment's phase, minus a penalty $\lambda$ per omitted phase. Two choices matter: (1) Averaging within segments rather than summing makes each segment's contribution independent of its duration, so the omission penalty can be set on the scale of a single segment's score. (2) The penalty is calibrated to chance: a segment with uninformative scores has mean log-probability $\approx-\log K$, so with $\lambda=\log K$ omitting a phase costs exactly what a chance-level segment would contribute; halving $\lambda$ collapses the alignment, while doubling it costs under 2 F1. A summed objective has no such scale: at the same penalty it lets long phases absorb short ones and needs a penalty 300 times larger to label the support videos as well.

\noindent\textbf{Exact solution.}
\Cref{eq:objective} is solved exactly by dynamic programming~\cite{bellman1957dp,sakoe1978dtw,rabiner1989hmm}. Let $\bar\ell_k(a,t)=\tfrac{1}{t-a+1}\sum_{\tau=a}^{t}\ell_{\tau,k}$ be the mean log-probability of phase $k$ over seconds $a$ to $t$, and $V_k(t)$ the best objective for the first $t$ seconds using phases $1,\dots,k$, with $V_0(0)=0$ and $V_0(t)=-\infty$ for $t>0$. Then
\begin{equation}
\begin{split}
    V_k(t) = \max\Big\{\, &V_{k-1}(t)-\lambda,\\
    &\max_{a\le t-L_{\min}+1}\big[V_{k-1}(a-1)+\bar\ell_k(a,t)\big]\Big\},
\end{split}
\label{eq:dp}
\end{equation}
where the first term omits phase $k$ and the second ends its segment at $t$, starting at $a$. Back-tracking from $V_K(T)$ recovers the optimal segmentation; a one-hour video is aligned in about a second on one CPU core. A phase documented as occurring at any time, such as ``other intervention'' in MultiBypass140~\cite{lavanchy2024multibypass}, gets one extra state per position, so it can be inserted at cost $\lambda$ before the order resumes (Supp.\ Sec.~A).

\subsection{Prototype Re-Alignment and Phase Memory}
\label{sec:memory}

Every second $t$ of a video is represented by a unit-norm descriptor pooled from the 16 contextual embeddings $\{\mathbf{h}_{t,j}\}$ of its window,
\begin{equation}
    \mathbf{x}_t = \mathrm{u}\Big(\tfrac{1}{16}\textstyle\sum_{j=1}^{16}\mathrm{u}(\mathbf{h}_{t,j})\Big),
    \qquad \mathrm{u}(\mathbf{a})=\mathbf{a}/\|\mathbf{a}\|_2 ,
    \label{eq:descriptor}
\end{equation}
and support clips are taken every 10\,s, each clip $c$ inheriting the aligned label $z_c$ of its centre second.

\noindent\textbf{Re-alignment.}
The aligned labels are derived from the labeller alone, so the text embeddings are their only evidence of what each phase looks like. Once the labels exist, the encoder provides a second, visual source: the mean descriptor of the clips assigned to phase $k$, $\mathbf{p}^{\circ}_k=\mathrm{u}\big(\sum_{c:\,z_c=k}\mathbf{x}_c\big)$, is a prototype in the encoder's own space whose similarity to a second's descriptor compares images with images. ORDO combines the two scores and aligns again:
\begin{equation}
    \mathbf{s}'_t = z\Big(\tfrac{0.3}{3}\textstyle\sum_{X\in\{R,N,P\}} z\big(\mathbf{s}^{X}_t\big) + 0.7\, z\big(\mathbf{x}_t^{\top}\mathbf{p}^{\circ}\big)\Big),
    \label{eq:realign}
\end{equation}
where $\mathbf{x}_t^{\top}\mathbf{p}^{\circ}$ is the vector of similarities to all $K$ prototypes, and a phase to which no clip was assigned receives similarity $-1$. The scores $\mathbf{s}'_t$ replace $\bar{\mathbf{s}}_t$ in the log-softmax of \cref{eq:scores}, the resulting log-probabilities are aligned with \cref{eq:dp}, and the prototypes are recomputed. Two rounds suffice: the second leaves 99\% of clip labels unchanged on Cholec80 and 94--97\% on the other datasets. The labeller term keeps label errors from reinforcing themselves, and the fixed order and minimum duration keep every round order-consistent.

\noindent\textbf{Prototypes and durations.}
The final memory holds one prototype per phase, the unit-normalised coordinate-wise median of the descriptors assigned to it, $\mathbf{p}_k = \mathrm{u}\big(\mathrm{med}_{c:\,z_c=k}\,\mathbf{x}_c\big)$, as in nearest-class-mean classification and prototypical networks~\cite{mensink2013ncm,snell2017protonet}; the mean is within 1 F1 (\cref{sec:analysis}). Normalisation lets frequent and rare phases compete on equal terms, and a phase with no assigned clip receives no prototype and is never predicted. The memory also records the lengths of each phase's aligned segments across the support videos.

\subsection{Duration-Aware Decoding}
\label{sec:decoding}

At test time the encoder embeds each second with \cref{eq:descriptor} and the prototypes give per-second log-probabilities $e_{t,k} = \tau\,\mathbf{x}_t^{\top}\mathbf{p}_k - \log\sum_j \exp(\tau\,\mathbf{x}_t^{\top}\mathbf{p}_j)$ with $\tau=10$. ORDO decodes the whole test video as a sequence of segments $(k_1,d_1),\dots,(k_M,d_M)$ of phases $k_m$ and durations $d_m$, consecutive phases distinct, maximising
\begin{equation}
    \sum_{m=1}^{M}\Big[\sum_{t\in\text{seg}_m} e_{t,k_m} + \log f_{k_m}(d_m) + \log A(k_{m-1},k_m)\Big],
    \label{eq:hsmm}
\end{equation}
an explicit-duration hidden semi-Markov model~\cite{rabiner1989hmm,yu2010hsmm} solved exactly by Viterbi decoding~\cite{viterbi1967error} over phases and durations. The duration model $f_k$ is a log-normal distribution fitted to the segment lengths of phase $k$ in the aligned support labels (standard deviation at least $0.1$, and pooled over phases when a phase has fewer than two segments), estimated from the same unlabelled videos as the prototypes. The transition model $A$ favours but does not enforce the documented order: from phase $k$ the next phase $k{+}1$ has probability $0.8$ and every other phase shares the remaining $0.2$ (uniform from the last phase), and the first segment may be any phase, $\log A(k_0,k_1)=-\log K$, so test predictions can revisit and skip phases where the evidence warrants it.

Every setting ($L_{\min}=30$\,s, $\lambda=\log K$, the weights of \cref{eq:realign}, two rounds, $\tau=10$, the transition probabilities) is shared across all procedures and datasets.
\section{Experiments}
\label{sec:experiments}

\subsection{Setup}
\label{sec:setup}

\noindent\textbf{Datasets.}
We evaluate on four public test sets covering three procedures and three centres. \textit{Cholec80}~\cite{twinanda2017endonet}: 80 laparoscopic cholecystectomies, seven phases; test operations 41--80 as in the released SurgCLIP evaluation~\cite{perez2025surglavi}, memory from six randomly chosen training operations (05, 07, 20, 22, 24, 39; 1,353 support clips). \textit{AutoLaparo}~\cite{wang2022autolaparo}: 21 laparoscopic hysterectomies, seven phases, official 10/4/7 split (4,024 support clips). \textit{MultiBypass140}~\cite{lavanchy2024multibypass}: 140 laparoscopic gastric bypasses from Bern and Strasbourg, twelve phases, one (``other intervention'') documented as occurring at any time; official fold-0 split per centre (40 support, 20 test videos), one memory per centre. All 357,420 test seconds (87 videos) are evaluated.

\noindent\textbf{Metrics.}
Following the SurgCLIP protocol~\cite{perez2025surglavi}, we report macro-F1 over all $K$ phases and accuracy, each computed per video and averaged over videos; a phase absent from a video's ground truth contributes zero whether or not it is predicted (ignoring absent unpredicted phases instead raises ORDO's mean by 3.4 F1 and the matched control's by 1.3). ORDO never predicts MultiBypass140's floating phase (2.5\% of Bern's test seconds, none of Strasbourg's); over the eleven ordered phases alone it scores 30.0 and 48.9 F1. Differences are tested with a paired bootstrap over test videos~\cite{efron1993bootstrap} (10{,}000 resamples, 95\% intervals).

\noindent\textbf{Baselines.}
Every number outside the published rows of \cref{tab:main} is our own, computed under one protocol on the same frozen features and test seconds. \textit{Zero-shot models}: our base model SurgCLIP-$\beta$~\cite{perez2025surglavi} and PeskaVLP~\cite{yuan2024peskavlp}; HecVL, SurgVLP and Qwen3-VL-8B~\cite{yuan2024hecvl,yuan2025surgvlp,bai2025qwen3vl} (Supp.\ Secs.~C and~S). \textit{Training-free adaptation methods} for CLIP on the same SurgCLIP-$\beta$ features and prompt ensemble: TDA~\cite{karmanov2024tda}, which caches pseudo-labelled test features, and the transductive ZLaP~\cite{stojnic2024zlap} and TransCLIP~\cite{zanella2024transclip}. \textit{Label-free baselines} use the same support videos and encoder as ORDO: the \emph{per-clip memory}, ORDO's memory with every support clip labelled independently by the arg-max of its own scores, from PeskaVLP or the prompt-averaged SurgCLIP-$\beta$; the \emph{cache}, which fuses support features with the zero-shot readouts without training~\cite{zhang2022tipadapter,karmanov2024tda}; and, as a transductive reference, ORDO's alignment applied directly to each test video. To separate order-constrained labelling from the refinements, every label-free baseline is also reported \emph{with the same refinements}: the decoder of \cref{sec:decoding} with durations from its own support labels and, for the per-clip memories, a per-clip counterpart of re-alignment (\cref{eq:realign} without the ordered dynamic program, then median prototypes). The per-clip memory built from the prompt-averaged SurgCLIP-$\beta$ scores with these refinements is the \emph{matched control}: it differs from ORDO only in labelling each support clip independently instead of in order. \textit{Methods that use labels} give context: linear probes~\cite{radford2021clip} on 16 or 32 annotated clips per phase (mean of three draws), Tip-Adapter~\cite{zhang2022tipadapter} (Supp.\ Sec.~C) and ORDO's memory built from ground-truth support labels, each with the decoder.

\noindent\textbf{Implementation details.}
All models are frozen at their public releases; the paraphrase prompts were written once and not tuned. No phase annotation is used to build or apply the memory. ORDO's six settings were set with annotated validation videos available and are shared across all datasets. TDA, ZLaP, TransCLIP, Tip-Adapter and the linear probes use their published hyperparameters, which favours ORDO, although these methods move the zero-shot scores by at most 3.0 F1 even with the test data to adapt on. Selecting the six settings on the Cholec80 validation operations alone and applying them unchanged elsewhere gives 52.1 F1 against 52.6, and leave-one-dataset-out selection gives 53.7 (Supp.\ Sec.~L).

\begin{table*}[t]
\centering
\caption{\textbf{Comparison with the state of the art and with every baseline under one protocol} (test macro-F1, \%). Published rows are as reported in their papers, each under its own evaluation protocol. ORDO is re-scored under each protocol in Supp.\ Sec.~B. SPA uses 32 annotated shots per phase, LaST does not state its averaging over videos, and ORDO leads it under both per-video and pooled scoring. All other rows use the same frozen features and every test second. Label-free methods use ORDO's support videos, and ``+ re-alignment and decoding'' gives a baseline ORDO's refinements. Among methods without annotated video, best per column in \textbf{bold}, second best \underline{underlined}. $^\ddagger$Adapts on each test video or test set. Brackets: 95\% bootstrap interval.}
\label{tab:main}
\small
\renewcommand{\arraystretch}{1.08}
\resizebox{\textwidth}{!}{%
\begin{tabular}{llccccc}
\toprule
Setting & Method & Cholec80 & AutoLaparo & MB140 Bern & MB140 Stras. & Mean \\
\midrule
\multirow{3}{*}{\shortstack[l]{Published,\\own protocols}}
 & SurgCLIP (full)~\cite{perez2025surglavi} & 50.5 & 56.4 & 19.7 & 30.8 & -- \\
 & LaST~\cite{zhang2026last}, trains on test videos & 58.3 & 61.0 & -- & -- & -- \\
 & SPA~\cite{yuan2025spa}, 32 shots per phase & 55.7 & 60.4 & 43.5 & 55.8 & -- \\
\midrule
\multirow{3}{*}{Zero-shot}
 & SurgCLIP-$\beta$~\cite{perez2025surglavi} & 39.8 & 47.9 & 13.7 & 24.3 & 31.4 \\
 & \quad prompt ensemble (\cref{eq:scores}) & 40.0 & 60.5 & 18.9 & 30.0 & 37.3 \\
 & PeskaVLP~\cite{yuan2024peskavlp} & 34.8 & 23.9 & 14.5 & 17.3 & 22.6 \\
\midrule
\multirow{3}{*}{\shortstack[l]{Training-free\\adaptation$^\ddagger$}}
 & TDA~\cite{karmanov2024tda} & 39.9 & 61.0 & 19.2 & 30.7 & 37.7 \\
 & ZLaP~\cite{stojnic2024zlap} & 39.7 & 60.4 & 20.4 & \underline{33.0} & 38.4 \\
 & TransCLIP~\cite{zanella2024transclip} & 40.4 & 61.8 & 19.4 & 30.9 & 38.1 \\
\midrule
\multirow{7}{*}{\shortstack[l]{Label-free,\\same support videos}}
 & Per-clip memory, PeskaVLP labels & 57.6 & 47.1 & 18.2 & 27.1 & 37.5 \\
 & \quad + re-alignment and decoding & \underline{64.0} & 51.7 & 14.1 & 28.4 & 39.6 \\
 & Per-clip memory, SurgCLIP-$\beta$ labels & 44.6 & 66.6 & 22.3 & 31.2 & 41.2 \\
 & \quad + re-alignment and decoding (matched control) & 49.3 & \textbf{68.6} & 23.7 & 30.7 & \underline{43.1} \\
 & Cache + zero-shot fusion~\cite{zhang2022tipadapter} & 58.0 & 46.3 & 23.2 & 29.2 & 39.2 \\
 & \quad + decoding & 63.9 & 46.5 & \underline{24.2} & 30.7 & 41.3 \\
 & Alignment on test videos$^\ddagger$ & 54.1 & 45.8 & 16.0 & 26.9 & 35.7 \\
\midrule
Ours & \textbf{ORDO} & \textbf{70.3} & \underline{67.6} & \textbf{27.5} & \textbf{44.8} & \textbf{52.6} \\
 & \scriptsize ORDO $-$ strongest label-free & \scriptsize $+6.3$ [$+4.5$, $+8.0$] & \scriptsize $-1.0$ [$-4.2$, $+1.8$] & \scriptsize $+3.3$ [$+0.2$, $+6.3$] & \scriptsize $+13.6$ [$+11.3$, $+15.9$] & \\
 & \scriptsize ORDO $-$ strongest test-time adaptation & \scriptsize $+16.2$ [$+11.0$, $+21.1$] & \scriptsize $+5.8$ [$+1.0$, $+9.1$] & \scriptsize $+7.1$ [$+5.3$, $+8.9$] & \scriptsize $+11.9$ [$+9.5$, $+14.1$] & \\
\midrule
\multirow{3}{*}{Uses labels}
 & Linear probe, 16 clips/phase + decoding & 66.9 & 73.4 & 39.1 & 56.6 & 59.0 \\
 & Linear probe, 32 clips/phase + decoding & 71.5 & 76.4 & 40.7 & 59.4 & 62.0 \\
 & ORDO memory, ground-truth support labels + decoding & 72.2 & 73.0 & 40.1 & 59.3 & 61.2 \\
\bottomrule
\end{tabular}}
\end{table*}
\subsection{Results}
\label{sec:results}

\begin{figure*}[t]
\centering
\includegraphics[width=\textwidth]{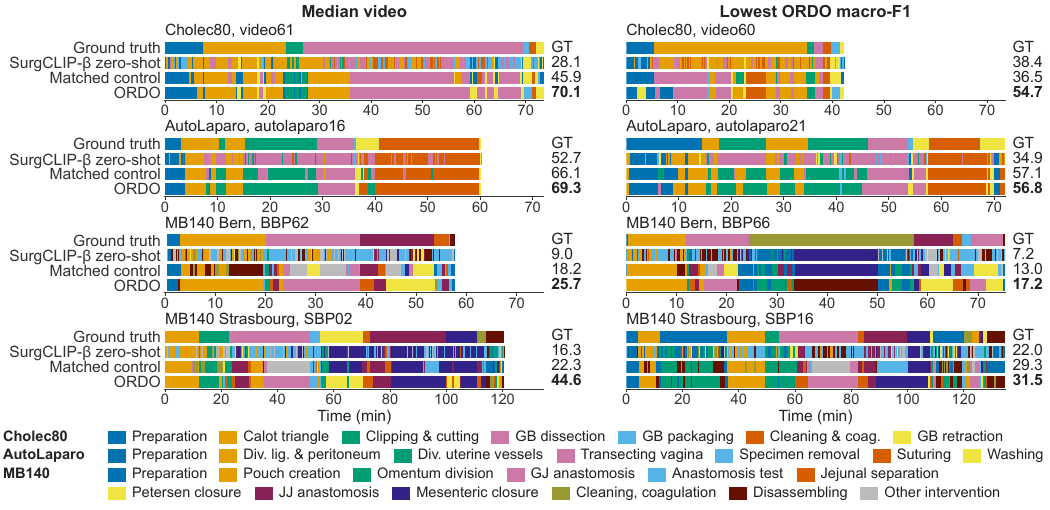}
\caption{\textbf{Test predictions on two videos per test set}: the video at the set's median ORDO macro-F1 (left; on AutoLaparo, among videos where ORDO is above its matched control) and the video with ORDO's lowest macro-F1 (right). Rows: ground truth, SurgCLIP-$\beta$ zero-shot, the matched control and ORDO, with each row's macro-F1 at its right. ORDO's output is contiguous, follows the documented order and, on AutoLaparo, revisits phases where the operation does; on the hardest videos its errors are whole phases rather than fragments.}
\label{fig:qualitative}
\end{figure*}

\noindent\textbf{ORDO sets a new label-free state of the art.}
\Cref{tab:main} compares ORDO with published label-free methods and with every baseline under one protocol; \cref{fig:qualitative} shows test predictions. ORDO reaches 70.3 macro-F1 (78.9\% accuracy) on Cholec80 and 67.6 (80.3\%) on AutoLaparo. This is 12.0 and 6.6 F1 above LaST~\cite{zhang2026last}, the previous state of the art, which trains on the test videos, and 8 to 20 F1 above the full SurgCLIP model~\cite{perez2025surglavi}, whose weights are not public, on every test set. SPA~\cite{yuan2025spa} uses 32 annotated shots per phase; ORDO leads it by 14.6 and 7.3 F1 on Cholec80 and AutoLaparo, and SPA stays ahead on the two MultiBypass140 centres. Under the segmental F1 of TASOT~\cite{mohamed2026tasot}, ORDO scores 86.6 and 92.1 against 53.1 and 57.3 (Supp.\ Sec.~B).

\noindent\textbf{ORDO outperforms test-time adaptation and improves every test video.}
Given the same features, the same prompt ensemble and the test data to adapt on, TDA, ZLaP and TransCLIP move the zero-shot row of \cref{tab:main} by at most 3.0 F1. ORDO leads each of them on every test set, by 5.8 to 30.6 F1. Over its frozen base model, ORDO gains 13.8 to 30.5 F1 and 21.0 to 36.0 accuracy points per set and improves F1 on every one of the 87 test videos. On Cholec80 it comes within 1.9 F1 of the same pipeline built from ground-truth support labels (72.2), above a linear probe trained on 16 annotated clips per phase and within 1.2 F1 of one trained on 32 (66.9 and 71.5, both with the same decoder); on the other three sets the probes stay 5.7 to 11.7 F1 ahead.

\begin{figure*}[t]
\centering
\includegraphics[width=\textwidth]{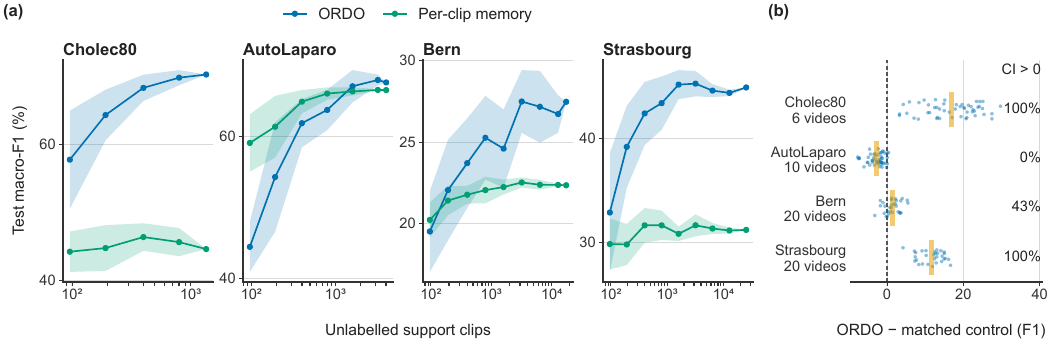}
\caption{\textbf{(a)} Test macro-F1 against the number of unlabelled support clips, ORDO versus the per-clip memory from the same SurgCLIP-$\beta$ scores (mean $\pm$ 1 s.d.\ over 10 random subsets per size). \textbf{(b)} ORDO minus its matched control over random support sets of the stated size (50 draws on Cholec80 and AutoLaparo, 30 on MultiBypass140): mean (bar) and share of draws whose 95\% interval lies above zero.}
\label{fig:analysis}
\end{figure*}

\noindent\textbf{The gain comes from labelling the support videos in order.}
ORDO is the strongest label-free method on Cholec80, Bern and Strasbourg, with both intervals in \cref{tab:main} above zero on each, and within 1 F1 point of the best one on AutoLaparo. The matched control, built from the same SurgCLIP-$\beta$ scores with the same refinements, isolates the labelling step: it trails ORDO by 21.0 F1 on Cholec80, 3.8 on Bern and 14.1 on Strasbourg. On Cholec80 the per-clip scores collapse onto the two visually dominant phases (\cref{fig:teaser}), so the per-clip memory built from them is weaker than PeskaVLP's; aligning the same scores makes 77\% of the support labels correct. The gain does not depend on which support videos are available (\cref{fig:analysis}b): over 50 random draws of six Cholec80 support videos ORDO beats its matched control every time, by $16.9\pm7.0$ F1 with the interval above zero in every draw, and likewise in all 30 draws of 20 Strasbourg videos, by $11.6\pm3.2$ F1. The six operations of \cref{sec:setup} rank at the 80th percentile of the draws, and a memory from all 34 training operations reaches 70.8 F1 (Supp.\ Secs.~E and~J). On Bern the margin grows with the amount of unlabelled video, from $-0.6$ with six support videos to $+1.4$ with 20 and $+3.8$ with 40; ORDO keeps improving where the per-clip memory saturates (\cref{fig:analysis}a).

\noindent\textbf{An archive of other operations beats the test video itself.}
Transductive alignment of each test video, given ORDO's full machinery (prompt ensemble, re-alignment on its own clips, median prototypes, the decoder) and its own tuned settings, reaches 48.8 F1 against ORDO's 52.6: ORDO is ahead by 9.2 on Cholec80 and 4.9 on Strasbourg and level on the other two (Supp.\ Sec.~N), without adapting to the test video and with only the encoder's 7-second window.

\subsection{Analysis}
\label{sec:analysis}

\begin{table}[t]
\centering
\caption{\textbf{Ablation and order controls} (test macro-F1, \%). Top: removing each refinement, both, and replacing median by mean prototypes; without both refinements, the mean-prototype variant is the labelling step alone. Middle: support labels from order-free rules that guarantee every phase is used, and from contiguous segments in the wrong order (best of 64 random orders), each with ORDO's refinements. Bottom: support labels from the phase order alone, without the labeller's scores.}
\label{tab:ablation}
\small
\setlength{\tabcolsep}{4pt}
\renewcommand{\arraystretch}{1.0}
\resizebox{\linewidth}{!}{%
\begin{tabular}{lccccc}
\toprule
Variant & Cholec80 & AutoLaparo & Bern & Stras. & Mean \\
\midrule
\textbf{ORDO} & 70.3 & 67.6 & 27.5 & \textbf{44.8} & 52.6 \\
\quad without re-alignment & 67.8 & 63.2 & 25.1 & 44.6 & 50.2 \\
\quad without decoding & 64.4 & 64.7 & 25.4 & 41.1 & 48.9 \\
\quad without both, mean prototypes & 63.2 & 63.0 & 22.9 & 40.8 & 47.5 \\
\quad without both, median prototypes & 63.4 & 62.9 & 23.3 & 41.0 & 47.6 \\
\quad mean instead of median prototypes & \textbf{70.7} & \textbf{68.6} & \textbf{27.6} & 44.0 & \textbf{52.8} \\
\midrule
Matched control (per-clip arg-max) & 49.3 & 68.6 & 23.7 & 30.7 & 43.1 \\
\quad prior-corrected arg-max & 37.6 & 60.4 & 23.9 & 32.2 & 38.5 \\
\quad top-$k$ clips per phase & 49.9 & 68.6 & 23.6 & 36.7 & 44.7 \\
\quad balanced optimal transport & 40.2 & 65.9 & 24.4 & 40.4 & 42.7 \\
\quad contiguous segments, wrong order & 41.0 & 39.8 & 24.2 & 30.3 & 33.8 \\
\midrule
Order-only labels, no labeller scores & 22.6 & 33.8 & 14.1 & 21.0 & 22.9 \\
\bottomrule
\end{tabular}}
\end{table}

\noindent\textbf{Enforcing the order is what matters; the aligner matters less.}
We replace ORDO's alignment with other labellings of the same scores, each with its labelling parameters selected on validation data and ORDO's refinements (Supp.\ Secs.~C and~F). Methods that only favour the order (order-biased Viterbi, ASOT~\cite{xu2024asot} and order-free Drop-DTW~\cite{dvornik2021dropdtw}) stay within 1.6 F1 of per-clip arg-max on average and trail ORDO's labelling step by 4.7 to 6.5 F1. Given the full refinements, order-biased Viterbi and ASOT reach 43.1 and 45.0 F1, and ASOT, which enforces temporal consistency without an order, recovers 13 to 27\% of ORDO's margin over the matched control on three sets and half of it on Strasbourg. Every method that enforces the order lands within 1 F1 of ORDO's labelling step on average, so the gain comes from the constraint rather than from the aligner. With re-alignment and decoding these alignments reach 49.2 to 50.5 F1 against ORDO's 52.6, and order-free Drop-DTW trails by 8.5.

\noindent\textbf{Both refinements contribute, and they compound.}
\Cref{tab:ablation} removes each refinement in turn. Together they add 7.1, 4.6, 4.6 and 4.0 F1 over the labelling step alone, every confidence interval excluding zero; each helps on every set, removing either costs 0.3 to 5.9 F1, and median and mean prototypes are within 1 F1. Order-only labels, which divide each support video into the documented phases with equal durations and receive the same prototypes and decoder, collapse to 14 to 34 F1: the order constrains the labeller's evidence and cannot replace it. On the zero-shot scores themselves the decoder recovers at most 1.7 F1, so decoding cannot replace the memory.

\noindent\textbf{The gain holds for a second base model.}
With PeskaVLP~\cite{yuan2024peskavlp} as the labeller, the encoder or both, ORDO leads its matched control in every pairing, by 8.5 to 11.6 F1 averaged over the four test sets, and significantly on all four with PeskaVLP as labeller and SurgCLIP-$\beta$ as encoder. On Cholec80, aligned labels improve the memory for all nine encoders we tested, by 5.0 to 23.3 F1 (Supp.\ Secs.~G and~P).

\noindent\textbf{Coverage and contiguity do not explain the gain.}
Ordered alignment does three things: it covers every phase, makes labels contiguous and places them in the documented sequence. Only the third matters (\cref{tab:ablation}, middle), as the matched control already covers every phase on all four sets, and order-free labellings that guarantee coverage reach 38.5 to 44.7 F1 with the same refinements, the best of them 20.4 F1 behind ORDO on Cholec80, 3.9 on Bern and 8.1 on Strasbourg. Contiguous segments in the wrong order are worse than per-clip labels.

\noindent\textbf{The order must be right; the recordings need not follow it.}
Swapping one adjacent pair of phases in the documented order costs ORDO 4 to 17 F1 on average over the possible swaps, and reversing the order collapses it to 5 to 18 F1 on every set. Deviations in the recordings matter far less: moving chunks of later phases before earlier ones in the Cholec80 support videos until 44\% of their seconds are out of order costs 2.8 F1 and leaves an 18-point margin over the matched control. The size of the gain follows how much the alignment improves the support labels. On Cholec80, Bern and Strasbourg it raises their accuracy by 13 to 20 points. On AutoLaparo the per-clip labels are already 68\% accurate and the alignment leaves them there, so its control is slightly ahead, ORDO leading on the phases performed once and trailing on the two the procedure returns to (Supp.\ Sec.~M). ORDO therefore helps most where the frozen labeller is weak or the procedure strictly ordered, and is neutral where per-clip labels are already good.
\section{Limitations and Conclusion}
\label{sec:conclusion}

ORDO is bounded by the frozen labeller: it can only correct errors that the documented order resolves. Whenever the labeller confuses phases regardless of order, as on MultiBypass140, a gap of 13 to 14 F1 to the pipeline built from ground-truth labels remains and annotated probes stay ahead; a stronger surgical VLM is the direct path forward. ORDO takes the documented phase order as an input and uses it as published. A memory is specific to the recording site (transferred between the MultiBypass140 centres it loses 1.6 to 11.1 F1) and is rebuilt locally in seconds. ORDO decodes whole recorded operations; without the decoder it loses 2 to 6 F1 and needs a 7-second look-ahead.

We introduced ORDO, which builds a surgical phase recogniser from unlabelled recordings of past operations and the documented phase order alone. Labelling each recording as a whole, in phase order, turns a frozen model's noisy scores into the labels that supply its prototypes and durations. Without annotation, training or adaptation to the evaluated videos, ORDO sets a new label-free state of the art on Cholec80 and AutoLaparo, and controlled experiments trace the gain to the order constraint rather than to the aligner. The two resources it needs, unlabelled recordings and a documented sequence of steps, exist for any standardised procedure. Extending ORDO beyond surgery-specific tasks is the natural next step. Code will be released.
\section*{LLM Usage Statement}
\label{sec:llm_usage}

We used LLM-based tools (OpenAI ChatGPT and Anthropic Claude) to edit and refine text written by the authors, including the related work and the framing of ideas and claims, and, through interactive use, to generate implementation code, experiment scripts, analyses of results and figure code. The authors reviewed, edited and approved all generated work and checked every reported number against its source output. We also gave drafts of the manuscript to both tools to obtain reviewer-style feedback. No LLM was used to create or annotate data. The authors take full responsibility for all content.
{
    \small
    \bibliographystyle{ieeenat_fullname}
    \bibliography{references}
}
\end{document}